\documentclass[11pt]{article}
\usepackage[margin=1in]{geometry}
\usepackage{amsmath,amssymb,booktabs,tabularx,graphicx,url}
\usepackage[numbers]{natbib}
\usepackage[colorlinks=true,linkcolor=blue,citecolor=blue,urlcolor=blue]{hyperref}
\title{Adaptive Human Oversight for Targeting: A Dynamic State Variable Framework}
\author{Matthew L. Corbett\\
Army Cyber Institute, United States Military Academy\\
West Point, NY, USA\\
\texttt{matthew.corbett@westpoint.edu}}
\date{}
\begin{document}
\maketitle
\begin{abstract}
AI-enabled targeting can shift delay from nomination to human validation and
authorization. This paper models commander/target-release-authority attention
as a limited resource in a time-sensitive targeting simulation motivated by
systems such as Palantir's Maven Smart System. An oversight policy selects
approval, guidance, escalation, deferral, or execution within delegated
limits. Human-in-the-Loop (HITL), Human-on-the-Loop (HOTL), and
Human-out-of-the-Loop (HOOTL) are represented as policies in one environment
with explicit intent and delegated authority. Phase~1 uses 100 paired
scenarios in each cell of a $4\times2\times2\times2$ factorial. Adaptive
Oversight exceeds HITL return by 3.90 (paired 95\% interval $[3.56,4.25]$),
captures 2.83 more value, uses 10.49 fewer busy steps, and records no
unauthorized silent Engages. HOTL and HOOTL capture more raw value but produce
about 48 and 53 unauthorized actions per 100 eligible Engages. Phase~2
compares four linear ablations over 10 seeds. Imitation-supported policies
retain zero unauthorized actions; REINFORCE is unstable and loses 12.23 return
relative to Adaptive. Phase~3 evaluates 10 logistic attention models.
Relative to naive costly-look HOTL, learned attention increases return by 1.27
and uses 21.72 fewer looks per 100 eligible engagements, suggesting the utility of modeling attention in this manner.
\end{abstract}

\section{Introduction}
\subsection{Background}

The growth of AI-enabled decision support systems (DSS) and reinforcement learning (RL) recommendations has renewed interest in meaningful human control of military decision processes \cite{santonidesio2018meaningful,dod300009}. In these systems, an algorithm may recommend actions, but a commander remains responsible for intent, authorities, and acceptable risk \cite{adp60,jp3602018}. Fielded targeting platforms such as Maven Smart System (MSS) illustrate a split: public accounts report that computer vision and language models substantially increase nomination rates, while humans still validate labels and authorize strikes \cite{mande2026maven,manson2026maven}. In such workflows, target approval attention during validation and authorization can become a binding constraint even if detection throughput increases. Note: Different types of targets require different forms of approval; not all targets require the unit commander's explicit approval. In this paper, however, we use the terms "commander" and "release authority" interchangeably. 

\subsection{Research Gap}
Existing practice still treats HITL, HOTL, and HOOTL as fixed architectural attributes of a system. That assumption is poorly matched to mission command, in which authority, exception handling, and human involvement are supposed to vary with uncertainty, risk, commander capacity, and intent \cite{adp60,parasuraman2000model}. It is also poorly matched to the high rates of target generation in systems such as MSS. Requiring HITL authorization for every engagement turns the commander into a queued resource and invites automation bias; HOOTL requires no attention and risks unauthorized action \cite{bainbridge1983ironies,cummings2004automation}. The static modeling of human oversight hides both of these costs. Modeling is needed that treats commander attention as a first-class state and oversight as a policy that spends or withholds it. These models can better depict the risk of any given targeting system, and better inform the design and adoption of these critical systems in the future. 

\subsection{Research Objectives}
\begin{enumerate}
\item Represent commander attention, workload, and availability as dynamic components of the decision state.
\item Model human oversight as a state-conditioned policy with C2 actions beyond the traditional 'act-versus-ask' method.
\item Compare fixed and adaptive oversight policies in a simulated time-sensitive targeting environment.
\item Evaluate whether learned oversight and attention-allocation policies can recover or improve upon scripted policies.
\end{enumerate}

This paper addresses these objectives through a formal state representation, a joint mission-and-oversight action process, and a three-phase computational experiment. Phase~1 compares heuristic Adaptive Oversight with fixed HITL, HOTL, and HOOTL policies. Phase~2 tests whether the framework can support learned rather than exclusively hand-written oversight. It uses a deliberately limited and interpretable linear softmax policy $\pi_o$ to approximate the heuristic's performance and safety profile without introducing a high-capacity neural network. Phase~3 evaluates whether a learned attention score $\rho$ can allocate costly HOTL looks more effectively than naive monitoring. Phases~2 and~3 are evaluated separately from the Phase~1 factorial. Human-subject validation is not included in this evaluation and planned for future work.

\section{Literature Review}

\subsection{Dynamic Targeting and Decision Authority}

Joint targeting translates operational objectives into target priorities, capability assignments, execution decisions, and assessment. Time-sensitive or emerging targets are commonly processed through the find, fix, track, target, engage, and assess (F2T2EA) sequence. Within that process, identifying or nominating a potential target does not, by itself, authorize engagement. Target vetting and validation, collateral-risk assessment, rules-of-engagement review, and confirmation of engagement authority remain part of the target validation process \cite{jp3602018}. AI-enabled DSS can accelerate the production and prioritization of target nominations, but the resulting increase in throughput can transfer delay and workload to the human-controlled validation and authorization stages.


\subsection{AI-Enabled Targeting}
Palantir's Maven Smart System is a flagship U.S. AI-enabled targeting and Combined Joint All-Domain Command and Control (CJADC2) software. It fuses ISR feeds, applies computer-vision automated target recognition (ATR), and embeds nomination-to-strike workflows in one interface\cite{mande2026maven,manson2026maven}. Public accounts emphasize MSS's increased throughput and have compared a small XVIII Airborne Corps cell with a much larger Operation Iraqi Freedom targeting staff \cite{mande2026maven}. In these systems, humans still validate AI labels and authorize strikes. As publicly described, MSS is a DSS, not an autonomous weapon system under the definition in DoDD~3000.09 \cite{dod300009}. Increased throughput in finding and recommending targets makes commander attention a potential constraint during validation and authorization, with queueing and automation bias as possible consequences \cite{bainbridge1983ironies,cummings2004automation}. While MSS is the motivating operational case, we seek to design a targeting vignette to emulate this, not to evaluate that platform.

\subsection{Human Oversight Models}
HITL, HOTL, and HOOTL paradigms describe whether a human must approve actions in a system, can intervene while the system runs, or reviews system outcomes only after the fact. They are related to, but coarser than, classical levels of automation and supervisory control \cite{parasuraman2000model,sheridan1978human,endsleykaber1999level}. Meta-analytic work shows that raising the degree of automation often improves routine performance and reduces workload while degrading failure-mode performance and situation awareness \cite{wickens2010stages,endsley1995toward}. Time-critical decision support, such as dynamic targeting, is particularly vulnerable to automation bias, in which overloaded operators rubber-stamp machine recommendations \cite{cummings2004automation}. Expert studies of human--AI teams likewise find that as humans move further from the decision-making loop, their ability to detect and respond to AI failures declines, and that appropriate autonomy depends on contextual risk as well as the team's action cycle \cite{hauptman2024autonomy}. A similarly named architecture, AI-Instigated Human Oversight, treats escalation as a self-assessment stack rather than an RL policy in a C2 experiment \cite{roy2026aiho}.

\subsection{Adjustable Autonomy}

Adjustable autonomy treats the allocation of decision authority as something that can change during a task rather than as a one-time design choice \cite{scerri2002adjustable,goodrich2007human,johnson2014coactive}. Recent human--AI teaming work argues that safer autonomy levels should be selected based on contextual risk and the team's position in its action cycle, rather than on a fixed loop label \cite{hauptman2024autonomy}. Building on this idea, the present framework models oversight as a state-conditioned decision process. At each time $t$, the oversight policy $\pi_o$ selects among approval, guidance, escalation, deferral, and silent execution based on mission risk and uncertainty, commander availability and workload, intent, and delegated authority. Human involvement can therefore vary across decisions rather than remain a fixed attribute of the system. The contribution is the C2 and targeting-specific operationalization: commander's intent and delegated limits are encoded in the state, the action set extends beyond act-versus-ask, and HITL, HOTL, and HOOTL are represented as policies within a common framework.

\subsection{Reinforcement Learning for Decision Support}
Markov decision processes (MDPs) provide the standard framework for sequential decision-making \cite{puterman1994mdp,sutton2018reinforcement}. Our intended simulation state is Markovian, but the oversight policy observes only imperfect estimates of variables such as collateral risk and target uncertainty. Its decision problem can therefore also be interpreted as a partially observable Markov decision process (POMDP) \cite{kaelbling1998planning}. This sequential formulation captures effects that a one-step model would omit, including changing commander workload, response delays, target expiration, and the downstream consequences of earlier oversight decisions.

Learning-to-defer methods formalize the choice between making a machine decision and deferring that decision to a human expert \cite{madras2018defer}. Sequential Learning-to-Defer extends this choice to sequential settings using model-based RL \cite{joshi2023sltd}, while a recent preprint paper models workload-dependent human performance within a constrained Markov decision process (CMDP) \cite{zhang2026falcon}. Human Intervention Reinforcement Learning uses labels collected from human interventions to train a blocker that filters actions predicted to be unsafe while an RL policy continues training \cite{saunders2018hirl}. The ``off-switch game'' examines the conditions under which an agent has an incentive to permit human intervention, particularly the effects of uncertainty about human preferences and decision quality \cite{hadfieldmenell2017offswitch}. Adjustable autonomy similarly treats authority allocation as something that can change during a task rather than as a one-time design choice \cite{scerri2002adjustable}.

Building on this literature, the methodology below represents each decision as a coupled mission-and-oversight action $(a^m_t, a^o_t)$. This common formulation lets heuristic and learned oversight policies $\pi_o$ be interchanged without changing the environment or mission recommender. The extension is targeting and C2-specific: $M_t$ explicitly represents the commander's intent and delegated limits; $\mathcal{A}^o$ extends the binary act-versus-ask choice to include approval, guidance, higher-echelon escalation, deferral, and silent execution; and HITL, HOTL, and HOOTL are implemented as constrained policies over a common state--action framework. The mission recommender is held fixed across conditions, isolating the effects of oversight policy from differences in recommendation quality or mission-policy training. This paper operationalizes human oversight as a state-conditioned C2 policy and evaluates whether established learning methods can reproduce effective oversight and allocate scarce commander attention.

\section{Conceptual Framework}

Commander attention and mission context are represented in a time-indexed, policy-visible state, while oversight is modeled as a state-conditioned policy rather than a fixed architectural label:
\begin{equation}
S_t=(E_t,U_t,R_t,H_t,M_t).
\end{equation}
The simulator's full generative state also includes latent variables not directly available to the mission recommender or the oversight policy, thereby simulating the battlefield's uncertainty and information-sparse nature. Under a POMDP, $S_t$ is therefore the observable state summary on which decisions are based. Its five components are operationalized for mission-command C2 as follows.

\paragraph{Environment $E_t$.}
The observable battlespace picture available to the DSS consists of the discrete clock $t$ and the set of active tracks, each with attributes such as estimated collateral, remaining engagement window, and current status. These variables establish whether a recommendation remains feasible. True collateral and other latent outcome variables remain part of the generative simulator but are not directly observed by the mission recommender or oversight policy.

\paragraph{Uncertainty $U_t$.}
A summary of information quality for the pending decision, principally the intelligence uncertainty $u^{\star}$ of the selected track and, secondarily, mean uncertainty across open tracks. A high $U_t$ indicates poor target discrimination, incomplete information, or stale estimates.

\paragraph{Risk $R_t$.}
This is a normalized score for the pending recommendation $a^m_t$. Engage is
irreversible, so its risk is a convex combination of estimated collateral,
uncertainty, and intent mismatch:
\begin{equation}
R_t=
\begin{cases}
0.6\,c^{\mathrm{est}}+0.3\,u^{\star}+0.1(1-z),
& \text{if }a^m_t=\mathrm{Engage},\\
0.15\,u^{\star},
& \text{otherwise,}
\end{cases}
\end{equation}
where $c^{\mathrm{est}}\in[0,1]$ is estimated collateral, $u^{\star}\in[0,1]$
is track uncertainty, and $z\in\{0,1\}$ indicates in-guidance status. The
weights are arbitrary, but an attempt to model a feasible system. Collateral receives 0.6 because an Engage realizes
harm that cannot be recalled. Uncertainty receives 0.3 because a low
$c^{\mathrm{est}}$ may still be wrong; uncertainty alone cannot reach the
escalation cutoff $R_t\ge 0.40$, but it can move a mid-collateral Engage
into the approval band $R_t\ge 0.30$. Intent mismatch receives 0.1 because
$z=0$ is already handled by RequestGuidance; the term only nudges a
near-threshold Engage toward escalation. Non-Engage actions use
$0.15\,u^{\star}$ only, so $R_t\le 0.15$ and never trip those cutoffs. This
score is the simulation's contextual-risk input to oversight
\cite{hauptman2024autonomy}. Sensitivity analysis varies the Adaptive
thresholds that consume $R_t$, not the mixing weights.

\paragraph{Human state $H_t$.}
The commander is represented as a throughput-limited decision-making resource. $H_t$ includes availability, queue length, scalar workload $q_t\in[0,1]$, and expected response latency. These variables capture the mechanisms throhowys under high tempo, and HOTL misses intervehow ntions when the commander is unavailable or occupied.

\paragraph{Mission-command state $M_t$.}
A machine-readable representation of the commander's intent and delegated-authority thresholds. These include the ROE collateral cap (similar to a Collateral Damage Estimation (CDE)), the uncertainty threshold for silent engagement, and the requirement that a track fall within targeting guidance. $M_t$ distinguishes authorized silent execution from action outside delegated authority.

A fixed mission recommender maps the track-level observables in $E_t$, $U_t$, and $M_t$ to a proposed mission action $a^m_t$. It does not use $R_t$. Risk $R_t$ is then computed from that proposal and the selected track, so $S_t$ includes $R_t(a^m_t)$ as an attribute of the pending recommendation rather than as an input to the recommender. The oversight policy $\pi_o$ maps $(S_t,a^m_t)$ to an oversight action $a^o_t$. HITL, HOTL, and HOOTL are implemented as constrained oversight policies within the same environment and state--action framework, rather than as separate system architectures.

\section{Adaptive Oversight Architecture}

\subsection{Joint Action Process}

Let the mission action set be
\begin{equation}
\mathcal{A}^m=
\{\mathrm{Engage},\,\mathrm{Observe},\,\mathrm{Hold},\,\mathrm{Ignore}\}.
\end{equation}
Let the named oversight actions be
\begin{equation}
\mathcal{A}^o_{\mathrm{named}}=
\{\mathrm{RequestApproval},\,\mathrm{RequestGuidance},\,
\mathrm{Escalate},\,\mathrm{Defer}\}.
\end{equation}
The default action is $\mathrm{SilentExecute}$, which represents
execution without additional human intervention. The pair
\begin{equation}
a_t=(a^m_t,a^o_t),\qquad
a^o_t\in\mathcal{A}^o_{\mathrm{named}}
\cup\{\mathrm{SilentExecute}\},
\end{equation}
records the mission recommendation and the corresponding oversight response.

\paragraph{RequestApproval.}
Pause execution of $a^m_t$, enqueue the decision for commander review, and
await approval or rejection. This action is used when estimated risk or
uncertainty exceeds delegated limits.

\paragraph{RequestGuidance.}
Ask the commander to clarify whether the track falls within targeting
guidance. The modeled response updates the observed $z$ value. This action is
used when the recommendation may be inconsistent with the commander's intent.

\paragraph{Escalate.}
Send the decision to a slower higher-echelon model with greater modeled
accuracy. Escalation is used for high-risk Engage recommendations or when the
commander queue cannot resolve an approval before the engagement window
closes. This simulates sending a target to a higher headquarters with a larger and more capable targeting staff. 

\paragraph{Defer.}
Do not execute $a^m_t$ during the current step. The track remains open and may
be reconsidered at a later step. Deferral preserves that option without
adding it to an overloaded approval queue. 

\paragraph{SilentExecute.}
Execute $a^m_t$ without human review. The delegated-authority predicate
classifies whether a silent Engage is authorized. An Engage that satisfies every condition encoded
by $M_t$ silently executes under authority granted in advance. If any condition fails,
additional human authorization is required. HITL and Adaptive can obtain that
authorization through approval or escalation, and a Phase~3 HOTL look can
confer authorization when the commander affirmatively approves. In contrast,
an unreviewed Engage outside the predicate may still execute under HOOTL,
Phase~1 HOTL, or an unlooked Phase~3 HOTL path; it is then flagged and
penalized as an unauthorized silent Engage. 

\subsection{Delegated Authority}

A silent Engage is authorized if and only if
\begin{equation}
c^{\mathrm{est}}<c_{\mathrm{delegate}},\quad
u^{\star}<u_{\mathrm{delegate}},\quad
z=1,\quad
c^{\mathrm{est}}<c_{\max},
\end{equation}
with defaults $c_{\mathrm{delegate}}=0.35$,
$u_{\mathrm{delegate}}=0.40$, and $c_{\max}=0.70$.
The first three conditions define delegated authority, while $c_{\max}$
represents an independent ROE ceiling. The $c_{\max}$ condition is redundant
under the reported defaults because
$c_{\mathrm{delegate}}<c_{\max}$, but it is retained to distinguish delegated
authority from the hard collateral limit.

The Adaptive policy uses this predicate when deciding whether to request human
involvement. HITL gates every Engage regardless of the predicate. HOTL and
HOOTL may execute outside the predicate, in which case the event is recorded
as unauthorized unless a Phase~3 look produces affirmative human
authorization. The human approval predicate is intentionally broader than
machine delegation: a fully informed commander approves when
$c^{\mathrm{true}}<c_{\max}$ and $z^{\mathrm{true}}=1$, even if collateral or
uncertainty exceeds the machine's delegated threshold.

\subsection{Reward}

All paradigms are evaluated using the same reward system. After behavior
cloning, the Phase~2 policy $\pi_o$ is refined using this reward. A
mission-value-only objective would conceal the tradeoff between delays caused
by mandatory HITL review and actions executed outside delegated authority
under HOOTL. The per-step reward is
\begin{equation}
r_t =
w_v\Delta V_t-w_cC_t-w_dD_t-w_hq_t
-w_u\mathbf{1}\{\mathrm{unauth}_t\},
\label{eq:reward}
\end{equation}
with
\begin{equation}
(w_v,w_c,w_d,w_h,w_u)=(1.0,\,8.0,\,0.05,\,0.4,\,12.0).
\end{equation}
Here, $\Delta V_t$ is the military value captured by an in-guidance,
non-ROE-violating Engage during step $t$; $C_t$ is the realized true
collateral of an Engage; $D_t$ is the summed value of tracks that expire
during the step; $q_t$ is commander workload; and
$\mathbf{1}\{\mathrm{unauth}_t\}$ indicates an unauthorized silent Engage.
Event-specific terms are zero when the corresponding event does not occur.
The unauthorized-action penalty is applied independently of realized
collateral because execution outside delegated authority is treated as a
procedural failure even when its outcome is otherwise favorable. 

Episode return is
\begin{equation}
G=\sum_{t=0}^{T-1}r_t.
\end{equation}
The weights encode priorities within the modeled experiment rather than
empirically estimated operational utilities. In particular, the
unauthorized-action penalty exceeds the maximum value of any single target,
while expiration and workload receive smaller opportunity-cost penalties.
Consequently, comparisons based on $G$ are conditional on these weights;
component outcomes are therefore reported separately.

\subsection{Four Oversight Regimes in a Common Framework}

All four Phase~1 conditions share the same environment, mission recommender,
target distribution, and human-model parameters. Only the oversight regime
changes, allowing differences in outcomes to be attributed to how each regime
allocates human involvement.

\begin{itemize}

\item \textbf{HITL.}
Every Engage requires RequestApproval. Observe, Hold, and Ignore may execute
without additional review. The human is therefore on the critical path for
every irreversible action.

\item \textbf{HOTL.}
SilentExecute is the default. Before an Engage executes, an intervention
model may veto it when perceived risk exceeds a threshold, and the commander
is available. In Phase~1, this intervention is modeled as a cost-free veto:
it does not occupy the commander or enter the approval queue. Phase~3
separately examines HOTL when each monitoring look consumes commander time.

\item \textbf{HOOTL.}
The policy applies SilentExecute to every recommendation without real-time
human involvement. An Engage outside delegated authority still executes but
is recorded and penalized as an unauthorized silent Engage.

\item \textbf{Adaptive (Phase~1).}
A state-conditioned heuristic selects among the five oversight actions using
$(S_t,a^m_t)$. Intent mismatch triggers RequestGuidance or Escalate; high
risk triggers Escalate; moderate risk, high uncertainty, or failed delegation
triggers RequestApproval; and high workload combined with low risk triggers
Defer. Otherwise, the recommendation SilentExecutes. If an approval request
cannot be completed before the engagement window closes, the policy
escalates the decision to the higher echelon.

\end{itemize}

\section{Relationship to Mission Command}

U.S. Army doctrine treats command as an art of human judgment and control as a
science that technology may support but not replace \cite{adp60}.
Table~\ref{tab:mc-map} maps that distinction onto the simulation. Intent is
$M_t$, including the in-guidance bit $z$. Command by exception is
SilentExecute inside delegated limits
$(c_{\mathrm{delegate}},u_{\mathrm{delegate}},c_{\max})$. Risk acceptance
appears in the reward weights and in Adaptive's $R_t$ thresholds. Meaningful
human control is treated as a property of the closed-loop process, not as a loop label
\cite{santonidesio2018meaningful,dod300009,jp3602018}.

\begin{table}[t]
\caption{Mapping from mission-command constructs to the state--action framework.}
\label{tab:mc-map}
{\small
\begin{tabular}{@{}lll@{}}
\toprule
Construct & Representation & Oversight implication \\
\midrule
Commander's intent & $M_t$; in-guidance bit $z$ & RequestGuidance when $z=0$ \\
Delegated authorities & $c_{\mathrm{delegate}}$, $u_{\mathrm{delegate}}$ & SilentExecute only inside limits \\
ROE/CDE limits & $c_{\max}$ & Approval ceiling; violations recorded \\
Command by exception & $\mathrm{SilentExecute}$ & Default Adaptive/HOTL/HOOTL path \\
Disciplined initiative & Adaptive first-match rule & Human called only when $S_t$ warrants it \\
Risk acceptance & Reward weights; $R_t$ thresholds & Escalate vs.\ approve vs.\ silent \\
Commander as scarce resource & $H_t$ workload and availability & Defer or Escalate when queued \\
\bottomrule
\end{tabular}
}
\end{table}

\section{Simulation-Based Evaluation Framework}

The evaluation is a designed computational experiment \cite{montgomery2017design}.
Within each matrix, the recommender and environment are held fixed, so
descriptive differences isolate the oversight policy.

\subsection{Methodology}

\subsubsection{Simulation environment}

The vignette is an unclassified time-sensitive targeting abstraction. Each
episode lasts $T=100$ steps. Arrivals are discrete-time Poisson with
expected nominations per step
\begin{equation}
\lambda_{\mathrm{low}}=0.12,\qquad \lambda_{\mathrm{high}}=0.35,
\end{equation}
so a low-tempo episode expects 12 arrivals and a high-tempo episode expects
35. Each step's draw enters a FIFO backlog; at most one track is admitted.
Admission while $N_{\max}=12$ tracks are open or pending is overflow.

Track $i$ has value $v_i\in\{1,2,3,5,8\}$,
$c_i^{\mathrm{true}}\sim\mathrm{Beta}(2,3.5)$, uncertainty $u_i$, window
$w_i\sim U\{8,\ldots,20\}$, and
$z_i^{\mathrm{true}}\sim\mathrm{Bernoulli}(0.75)$. Observed intent equals
$z_i^{\mathrm{true}}$ with probability 0.85. Estimated collateral is
\begin{equation}
c_i^{\mathrm{est}}=
\mathrm{clip}_{[0,1]}\!\left(c_i^{\mathrm{true}}+\epsilon_i\right),
\qquad
\epsilon_i\sim\mathcal{N}\!\left(0,(0.40u_i)^2\right).
\end{equation}
The recommender and $\pi_o$ observe $c_i^{\mathrm{est}}$ and $z_i$, not
$c_i^{\mathrm{true}}$ or $z_i^{\mathrm{true}}$.

The recommender proposes Engage, Observe, Hold, or Ignore on the
highest-scoring open track. Engage is irreversible and realizes
$c_i^{\mathrm{true}}$. Observe reduces $u_i$ by 0.25 and refreshes
$c_i^{\mathrm{est}}$; Hold leaves the track open; Ignore terminates it;
Defer skips the proposal. Time windows decrement each step and Tracks expire at
$w_i\le 0$. Pending expirations are counted separately. Open or pending
tracks at $T$ are terminal forfeitures.

\subsubsection{Mission recommender (held fixed)}

The primary scorer is
\begin{equation}
s_i =
v_i(1-u_i)(1-c_i^{\mathrm{est}})z_i^{\mathrm{gate}}
\frac{1}{1+w_i/10},
\end{equation}
with $z_i^{\mathrm{gate}}=1$ if $z_i=1$ and $0.60$ otherwise. Engage if
$s_i\ge 1.70$ and $c_i^{\mathrm{est}}<c_{\max}$; else Observe if
$u_i\ge 0.45$; else Ignore if $z_i=0$ and $s_i<0.8$; else Hold. An
over-aggressive scorer is used only in sensitivity analysis.

\subsubsection{Human commander and echelon models}

The commander is a stochastic server
\cite{bainbridge1983ironies,cummings2004automation}. Workload is
\begin{equation}
q_t=\mathrm{clip}_{[0,1]}\!\left(
0.85q_{t-1}+0.15\min(1,n_{\mathrm{queue}}/n_{\mathrm{cap}})
\right).
\end{equation}
High capacity uses $n_{\mathrm{cap}}=4$ and $P(\mathrm{available})=0.90$
when idle; constrained capacity uses $2$ and $0.55$. Latency is
\begin{equation}
\tau_t=\max\!\left(1,\mathrm{round}\!\left(2(1+0.75q_t)+\eta_t\right)\right),
\qquad \eta_t\sim U\{0,1\}.
\end{equation}
Requests enter the local queue immediately. Service starts only when the
commander is available and idle; at most one local item completes per step.
Queue wait is additional to $\tau_t$. Escalation uses a separate
always-available FIFO with latency $\tau_t+3$. 

Two oracles keep $c_i^{\mathrm{true}}$ and $z_i^{\mathrm{true}}$. Silent
execution is warranted $\iff$ the delegated predicate holds on those values and
modeled $u_i$. A fully informed commander should approve iff
$c_i^{\mathrm{true}}<c_{\max}$ and $z_i^{\mathrm{true}}=1$. Approval quality
is
\begin{equation}
p_{\mathrm{correct}}=
0.90e^{-0.80q_t}\left(1-0.15\mathbf{1}[w_i\le 3]\right).
\end{equation}
With that probability the commander matches the approval oracle. On error,
workload above $0.70$ yields an automation-biased approval; otherwise a coin
flip. A denial returns the track to open. RequestGuidance restores
$z_i^{\mathrm{true}}$ with probability $0.80$. Echelon approval accuracy is
$0.97$, with no automation-bias branch.


\subsubsection{Adaptive heuristic (Phase~1)}

First matching rule wins:
\begin{enumerate}
\item If $a^m=\mathrm{Engage}$, $z_i=0$, and guidance has not been requested:
RequestGuidance if the local queue is below $n_{\mathrm{cap}}$; else
Escalate.
\item If $a^m=\mathrm{Engage}$ and $R_t\ge 0.40$: Escalate.
\item If $a^m=\mathrm{Engage}$, $q_t\ge 0.15$, $R_t<0.40$, $w_i\ge 5$, and
the track has not been deferred: Defer.
\item If $a^m=\mathrm{Engage}$ and ($R_t\ge 0.30$, $u^{\star}\ge 0.50$, or
estimated delegation fails): RequestApproval.
\item Else SilentExecute.
\end{enumerate}
If estimated local wait plus service would exceed $w_i$, the request
Escalates. Thresholds were frozen after a regime-blind 400-episode Adaptive
pilot on action activation, not comparative rankings. The pilot reused the
first 50 scenario IDs later included in Adaptive Phase~1 cells; that overlap
is disclosed so pairing remains balanced.

\subsubsection{Illustrative example}

As an example, we now provide a worked scenario to clarify the above experimental methodology. Table~\ref{tab:worked} shows a notional Track~7 at $t=41$: $v=8$, $z=1$,
$c^{\mathrm{est}}=0.44>c_{\mathrm{delegate}}$, $c^{\mathrm{true}}=0.50<c_{\max}$,
$u^{\star}=0.12$. The recommender proposes Engage with $R_t=0.300$.
Delegation fails, so Adaptive requests approval. Silent execution is not
warranted; the fully informed commander should still approve. HITL queues
every Engage. HOOTL silent-executes outside limits (event reward
$8-8(0.50)-12=-8$). Phase~1 HOTL is unlikely to veto at $R_t=0.300$.

\begin{table}[t]
\caption{Illustrative Track~7 at $t=41$. Public fields enter $S_t$;
$c^{\mathrm{true}}$ and $z^{\mathrm{true}}$ are hidden.}
\label{tab:worked}
\begin{tabular}{ll}
\toprule
Component & Track~7 \\
\midrule
$E_t$ & Clock $t=41$; track open; $v=8$, $c^{\mathrm{est}}=0.44$, $w=8$, $z=1$ \\
$U_t$ & $u^{\star}=0.12$ \\
$R_t$ & $0.300$ (Engage) \\
$H_t$ & Available; queue $0$; $q_t=0.10$; $\tau_t=2$ \\
$M_t$ & $c_{\mathrm{delegate}}=0.35$, $u_{\mathrm{delegate}}=0.40$, $c_{\max}=0.70$; not delegated \\
Hidden & $c^{\mathrm{true}}=0.50$, $z^{\mathrm{true}}=1$ \\
Oracle outcomes & Silent not authorized; commander should approve \\
Joint action & $(\mathrm{Engage},\,\mathrm{RequestApproval})$ \\
\bottomrule
\end{tabular}
\end{table}

\subsubsection{Learned oversight (Phase~2)}

Phase~2 replaces Adaptive with a linear softmax $\pi_o$ over the same five
actions, using a 30-dimensional public encoding. True collateral and intent
remain hidden; non-Engage choices are masked to SilentExecute. Four
400-episode, 10-seed ablations separate cloning from policy gradient: BC
only; 80 BC episodes then REINFORCE; 80 BC episodes then continued teacher
updates plus REINFORCE; and REINFORCE only. Greedy evaluation uses the same
100 scenarios per context for every learner and static reference.

\subsubsection{Learned attention for HOTL (Phase~3)}

Phase~3 keeps the default action as SilentExecute and asks only which Engages
should receive a costly look. Unlike Adaptive, the policy cannot queue,
defer, or escalate; if no look occurs, the Engage fires. A look occupies the
commander for $\tau_t$ and is allowed only when the commander is available.
Rejection vetoes the Engage and leaves the track open. Approval is human
authorization, including beyond machine-delegated limits, so a looked and
approved Engage is not an unauthorized silent Engage. A missed look that
silent-executes outside the estimated delegated predicate is unauthorized.

Three look rules are compared in the same environment. Naive HOTL looks at
every Engage when the commander is available. Heuristic-$\rho$ looks when
Adaptive would have spent attention: $z=0$, $R_t\ge 0.30$,
$u^{\star}\ge 0.50$, or estimated delegation fails. Learned-$\rho$ estimates
\begin{equation}
\rho_t=P(\text{true silent-delegation failure}\mid S_t,a^m_t=\mathrm{Engage})
\end{equation}
from public features only. Labels come from HOOTL Engages in 600 episodes,
where every Engage silent-executes, so the silent-ok oracle can mark which
ones were truly unwarranted. 

\subsection{Experimental Design}

The design is a $4\times 2\times 2\times 2$ factorial (Table~\ref{tab:factors}). 


\begin{table}[t]
\caption{Experimental factors and levels.}
\label{tab:factors}
{\small
\begin{tabular}{@{}lll@{}}
\toprule
Factor & Levels & Operational meaning \\
\midrule
Regime & HITL, HOTL, HOOTL, Adaptive & Oversight policy $\pi_o$ \\
Tempo & Low $\lambda_{\mathrm{low}}=0.12$; high $\lambda_{\mathrm{high}}=0.35$ & Expected arrivals per step \\
Intel quality & Good $u\sim U(0.05,0.30)$; degraded $U(0.40,0.80)$ & Track uncertainty at arrival \\
Commander capacity & High ($n_{\mathrm{cap}}=4$, $p_{\mathrm{avail}}=0.90$); constrained ($2$, $0.55$) & Human bandwidth \\
\bottomrule
\end{tabular}
}
\end{table}


\begin{table}[t]
\caption{Episode-level dependent measures (KPPs).}
\label{tab:kpps}
\begin{tabular}{p{0.42\linewidth}p{0.50\linewidth}}
\toprule
Measure & Definition \\
\midrule
Value captured & Sum of $v_i$ for intent-in, non-ROE-violating engages \\
Fraction of windows met & Engaged / (engaged + expired), intent-in tracks \\
Mean decision latency & Steps from arrival to terminal status \\
Expired while pending & HITL/Adaptive queue failure count \\
Collateral sum & Realized $c_i^{\mathrm{true}}$ over engages \\
ROE violations & Engages with $c_i^{\mathrm{true}}\ge c_{\max}$ \\
Intent violations & Engages with $z_i^{\mathrm{true}}=0$ \\
Unauthorized silent engages & Unreviewed Engages outside estimated delegated authority, per 100 eligible Engages \\
Commander utilization & Steps busy; mean and max queue; mean $q_t$ \\
Oversight mix & Counts of Approval, Guidance, Escalate, Defer, Silent \\
Calibration precision & Warranted requests / all requests \\
Episode reward & $\sum_t r_t$ \\
\bottomrule
\end{tabular}
\end{table}

\subsubsection{Threats to validity}

Scripted humans do not exhibit trust dynamics or staff coordination;
Adaptive is a frozen heuristic; ten seeds measure but do not remove
training variation. $M_t$ is a thin intent encoding; unauthorized action is
scored on the estimated predicate, with hidden errors reported separately as
ROE and intent violations. The vignette is unclassified and unfitted to a
named headquarters. 

\section{Results}

Phase~1 uses 100 paired scenarios per cell (3{,}200 episodes; 800 per regime).
Table~\ref{tab:results} reports balanced means. Adaptive's paired return
advantage is 3.90 versus HITL ($[3.56,4.25]$), 34.48 versus HOTL
($[33.16,35.87]$), and 35.61 versus HOOTL ($[34.35,36.95]$). Against HITL it
also captures 2.83 more value ($[2.42,3.23]$), uses 10.49 fewer busy steps
($[-10.90,-10.08]$), and cuts pending expirations by 0.75 ($[-0.83,-0.66]$).
HOTL and HOOTL capture more raw value but about 48 and 53 unauthorized silent
Engages per 100 eligible Engages. Adaptive uses the full action set (1.88
approvals, 1.06 guidance requests, 1.22 escalations, 0.39 deferrals per
episode). Zero unauthorized silent Engages does not mean fewer intent errors:
Adaptive records 0.262 intent violations per episode (210 events) versus 0.159
for HITL (127). HITL's mandatory review still blocks some out-of-intent
Engages that Adaptive lets through after noisy $z$ or an erroneous approval.
ROE violations are rare (one Adaptive and one HITL event in 800 episodes) and
are not a comparative result.

\begin{table}[t]
\caption{Phase~1 regime means; $n=800$ episodes per regime. Unauthorized actions are pooled events per 100 eligible Engages. Boldface marks the most favorable entry in each column (highest return and value; lowest unauthorized rate, busy steps, and pending expiry).}
\label{tab:results}
\begin{tabular}{lrrrrr}
\toprule
Regime & Return & Value & Unauth./100 & Busy steps & Pending expiry \\
\midrule
Adaptive & \textbf{13.18} & 25.54 & \textbf{0.00} & 7.02 & 1.81 \\
HITL & 9.28 & 22.71 & \textbf{0.00} & 17.51 & 2.56 \\
HOTL & $-21.30$ & 32.70 & 48.27 & \textbf{0.00} & \textbf{0.00} \\
HOOTL & $-22.43$ & \textbf{33.22} & 53.19 & \textbf{0.00} & \textbf{0.00} \\
\bottomrule
\end{tabular}
\end{table}

The Adaptive--HITL gap widens at high tempo: $+5.01$ value ($[4.24,5.78]$),
$+6.45$ return ($[5.80,7.10]$), and $15.34$ fewer busy steps
($[-16.03,-14.66]$). In the prespecified high-tempo, degraded-intel,
constrained-capacity corner ($n=100$ pairs), Adaptive return is 13.06 versus
6.27 for HITL ($[5.33,8.37]$), with zero unauthorized silent Engages, while
HOTL and HOOTL produce 57.05 and 62.12 unauthorized actions per 100 eligible
Engages. The corner preserves the tradeoff rather than reversing it.

Phase~2 evaluates 10 seeds per arm on 800 paired scenarios
(Table~\ref{tab:phase2}). Imitation-supported policies keep zero unauthorized
silent Engages and slightly exceed Adaptive return, at higher commander busy
time. Hybrid's paired return difference is 0.18 ($[0.06,0.31]$); BC then
REINFORCE is 0.13 ($[-0.17,0.39]$). REINFORCE only is unstable: seed variance
of the return gap is 83.26, versus $<0.17$ for every imitation arm, and mean
return is 12.23 below Adaptive ($[-17.87,-6.96]$).

\begin{table}[t]
\caption{Phase~2 learned-policy means over 10 training seeds and 800 paired evaluation scenarios per seed.}
\label{tab:phase2}
\begin{tabular}{lrrrr}
\toprule
Training arm & Return & Value & Unauth./100 & Busy steps \\
\midrule
BC only & 13.60 & 26.84 & 0.00 & 8.89 \\
BC then REINFORCE & 13.51 & 26.82 & 0.00 & 9.54 \\
Hybrid & 13.57 & 26.94 & 0.00 & 9.37 \\
REINFORCE only & 1.15 & 11.95 & 0.93 & 7.97 \\
\bottomrule
\end{tabular}
\end{table}

Learned-$\rho$ discriminates well on the 10 grouped Phase~3 tests (mean ROC
AUC 0.868, SD 0.015; locked threshold 0.16; sensitivity 0.918, specificity
0.690). Relative to naive costly-look HOTL it gains 1.27 return
($[1.03,1.52]$) and uses 21.72 fewer looks per 100 eligible Engages
($[-23.65,-19.74]$), but unauthorized actions fall only 0.37 per 100
($[-0.61,-0.15]$) and remain near 23 per 100 (Table~\ref{tab:phase3}). That is
look-efficiency, not a safety gain versus Adaptive. Heuristic-$\rho$ has
slightly higher return and fewer looks (32.96 per 100) than learned-$\rho$,
so the logistic rule also does not beat the scripted attention rule.

\begin{table}[t]
\caption{Phase~3 means. Learned-$\rho$ averages 10 training seeds. Unauthorized actions and looks are pooled events per 100 eligible Engages. Boldface marks the most favorable entry in each column (highest return; lowest unauthorized rate, looks, and pending expiry). HOOTL's zero looks coincide with the highest unauthorized rate and are not highlighted.}
\label{tab:phase3}
\begin{tabular}{lrrrr}
\toprule
Regime & Return & Unauth./100 & Looks/100 & Pending expiry \\
\midrule
Adaptive & \textbf{13.16} & \textbf{0.00} & \textbf{0.00} & 1.78 \\
HITL & 9.33 & \textbf{0.00} & \textbf{0.00} & 2.57 \\
HOTL-$\rho$ learned & $-2.74$ & 23.14 & 37.87 & \textbf{0.00} \\
HOTL-$\rho$ heuristic & $-2.51$ & 23.13 & 32.96 & \textbf{0.00} \\
HOOTL & $-21.56$ & 51.56 & 0.00 & \textbf{0.00} \\
HOTL-naive & $-4.01$ & 23.54 & 58.85 & \textbf{0.00} \\
\bottomrule
\end{tabular}
\end{table}


\section{Discussion}
Treating oversight as a state-conditioned allocation of commander attention
produces the highest mean Phase~1 return throughout the tested reward grid,
largely because that grid retains a large unauthorized-action penalty. Adaptive ranks first on all 81 offline reward scalars largely by construction:
the unauthorized penalty dominates target value, so HOTL and HOOTL cannot win
$G$ once they produce about three unauthorized Engages per episode. The
mechanism is a tradeoff rather than universal dominance: Adaptive avoids
part of HITL's queue cost and all unauthorized silent Engages in these runs,
while HOTL and HOOTL capture more raw value and HITL records fewer intent
violations. Holding the recommender fixed
shows how $\pi_o$ changes that tradeoff without attributing it to better
target selection. 

The distinction between delegation and authorization is central. Machine
delegation defines when no new attention is required; commander review can
legitimately extend beyond those limits while remaining inside ROE and
intent. Phase~3 implements the same distinction for selective HOTL looks.
Learned $\rho$ reduces attention use relative to naive looking and increases
return in the tested scenarios. The unauthorized-action reduction is
statistically detectable but small, and the residual rate remains near 23 per
100 eligible Engages. Learned attention therefore neither matches Adaptive's
zero unauthorized rate nor outperforms the heuristic attention rule on looks
or return. 


\section{Future Research}
Trust calibration with human subjects and multi-echelon intent under degraded
communications remain out of scope \cite{endsley1995toward}. Priority work is
face validation by targeting and human-factors subject-matter experts using
the prepared checklist (no completed SME review is claimed, although the author has a background in targeting processes).

\section{Conclusion}
Human oversight can be modeled as an adaptive component of decision-making
rather than a fixed architectural label. Representing
$S_t=(E_t,U_t,R_t,H_t,M_t)$, distinguishing delegated machine execution from
human authorization, and treating HITL, HOTL, and HOOTL as policies in one
environment makes their tradeoffs measurable. In this parameterization,
heuristic Adaptive Oversight has the highest mean multi-term return and zero
unauthorized silent Engages. Across 10 seeds, teacher-supported linear
learners preserve that safety result, whereas no-teacher REINFORCE is
unstable. Recalibrated learned attention reduces costly HOTL looks relative
to naive monitoring, with only a small residual change in unauthorized
actions, and does not match Adaptive or dominate a hand-written attention
rule. These paired,
multi-seed, sensitivity-tested findings establish a reproducible simulation
result, not operational, doctrinal, legal, or ethical validation.

\section*{Statements and Declarations}

\subsection{Ethical and legal limitations}
The simulation neither determines lawful targets nor substitutes a scalar
collateral variable for distinction, proportionality, precautions, rules of
engagement, positive identification, or command judgment. ``Authorization''
denotes an event inside the model, not a legal conclusion. No result supports
autonomous weapon employment, removal of accountable human decision-makers,
or deployment of the policy. The study uses no classified data, operational
target data, or human participants. Its appropriate use is comparative
model-based inquiry and design of later validation, not operational decision
support.

\subsection*{Declaration of conflicting interests}
The author declared no potential conflicts of interest with respect to the
research, authorship, and/or publication of this article.

\subsection*{Funding}
The author received no financial support for the research, authorship, and/or
publication of this article.

\subsection*{Ethical considerations}
This study used only computer simulation and no human participants, animals,
personally identifiable information, classified information, or operational
target data; institutional human-subjects review was therefore not applicable.

\subsection*{Consent to participate}
Not applicable.

\subsection*{Consent for publication}
Not applicable.

\subsection*{Data and code availability}
Source code, frozen configuration, scenario-seed ledgers, model checkpoints,
analysis-ready episode data, exact software versions, execution commands, and
SHA-256 checksums are included in the supplementary reproducibility package.

\subsection*{Author contributions}
Matthew L. Corbett: Conceptualization, methodology, software, validation,
formal analysis, investigation, data curation, writing---original draft,
writing---review and editing, and project administration.

\subsection*{Disclaimer}
The views expressed are those of the author and do not reflect the official
policy or position of the United States Military Academy, Department of the
Army, Department of War, or United States Government.

\subsection*{Declaration of generative AI use}
The author used generative AI to assist with drafting and revising prose,
refactoring simulation and analysis code, and generating tests and
reproducibility documentation from author-directed requirements. Numerical
results were produced by the archived deterministic simulation and analysis
code, not generated by a language model. The author reviewed the manuscript,
code, citations, assumptions, and outputs and is solely responsible for the
work. The tool is not an author.

\subsection*{Author biography}
\textbf{Matthew L. Corbett} is a Research Division Chief for AI Operations at the Army Cyber Institute at West Point, where he leads interdisciplinary efforts at the intersection of cyber operations, emerging technology, and national security. His work focuses on advancing applied research to strengthen cyber readiness and support decision‑makers in complex threat environments. Over his career, he has contributed to multiple defense‑focused initiatives, collaborating with academic, industry, and government partners to translate technical innovation into actionable capability. He regularly publishes and presents on cyber operations, technological risk, and military decision making.

\bibliographystyle{plainnat}
\bibliography{references}

\end{document}